\documentclass[lettersize,journal]{IEEEtran}
\usepackage{amsmath,amsfonts}
\usepackage{algorithmic}
\usepackage{algorithm}
\usepackage{array}
\usepackage[caption=false,font=normalsize,labelfont=sf,textfont=sf]{subfig}
\usepackage{textcomp}
\usepackage{stfloats}
\usepackage{url}
\usepackage{verbatim}
\usepackage{graphicx}
\usepackage{cite}
\usepackage{svg}
\usepackage{bbding} 
\usepackage{mathrsfs}
\usepackage{booktabs}

\usepackage{makecell}
\usepackage{float}
\usepackage{color}
\usepackage{dsfont}
\usepackage{bbm}
\usepackage{multirow}

\usepackage{threeparttable}

\begin{document}

\title{SeamPainter: Learning to Paint around Cutting Seam for Image Stitching}

\author{Lang Nie,~\IEEEmembership{Member,~IEEE}, Guanyu Chen, Yuzhu Tao, Yuan Mei, Bin Xiao,~\IEEEmembership{Senior Member,~IEEE}
		
\thanks{Lang Nie, Guanyu Chen and Bin Xiao are with the School of Artificial Intelligence, Chongqing University of Posts and Telecommunications, Chongqing 400065, China (e-mail: nielang@cqupt.edu.cn, s250332001@stu.cqupt.edu.cn, xiaobin@cqupt.edu.cn). }
\thanks{Yuzhu Tao is with the Institute of Information Science, Beijing Jiaotong University, Beijing 100044, China, and also with the Visual intelligence + X International Joint Laboratory of the Ministry of Education, Beijing 100044, China (e-mail: taoyuzhu@bjtu.edu.cn). }
\thanks{Yuan Mei is with the Department of Aeronautical and Aviation Engineering, The Hong Kong Polytechnic University, Hong Kong, China (e-mail: yyuan.mei@connect.polyu.hk). }
\thanks{This work was supported by the National Natural Science Foundation of China (NSFC) under Grants 62502057, 62536002, and 62561160098. (Corresponding author: Bin Xiao.)\\
 }
 }

\markboth{Journal of \LaTeX\ Class Files,~Vol.~14, No.~8, August~2021}%
{Shell \MakeLowercase{\textit{et al.}}: A Sample Article Using IEEEtran.cls for IEEE Journals}


\IEEEpubid{%
    \parbox{\textwidth}{%
        \centering
        \normalfont\footnotesize
        Copyright \copyright\ 2026 IEEE.
        Personal use of this material is permitted.
        However, permission to use this material for any other
        purposes must be obtained from the IEEE by sending
        an email to pubs-permissions@ieee.org
    }%
}

\maketitle

\begin{abstract}
\label{sec:Abstrat}
Seam cutting serves as an effective approach to eliminate parallax artifacts in image stitching, with the core goal being to find an optimally aligned path within the overlapping regions. However, this method is inherently limited by its reliance on the quality of image alignment. In complex scenes where perfect alignment is difficult to achieve, finding a seam that avoids all visual conflicts (\textit{e.g.}, structural misalignment and color fluctuation) in warped images remains challenging. 
In this paper, we present a novel Stitch-and-Repair paradigm with \textbf{SeamPainter}, a generative seam reconstruction model that synthesizes high-fidelity content on potential low-quality seam regions. 
It redirects the powerful priors of multimodal large language model (MLLM) into context-aware reconstruction of the seam regions. Furthermore, it incorporates hierarchical fine-grained guidance according to seam evaluation, enabling the model to reconstruct seam content while mitigating the introduction of hallucinations. To enable effective training, we construct a synthetic dataset, named \textbf{SynSeam}, to simulate real-world seam-cutting failures. To achieve it, we first create perfectly stitched panoramas from perspective images and then deliberately inject seam-level artifacts, including structural misalignment and color fluctuation. This allows SeamPainter to master complex restoration strategies and the ability to maintain visual coherence across the seam regions. Compared with existing seamless stitching methods, SeamPainter demonstrates superior visual quality along the seam and can be flexibly integrated into various seam-cutting pipelines.
The code and dataset are available at {\color{red}\url{https://github.com/guanyu127/SeamPainter}}.
\end{abstract}

 


\section{Introduction}

\begin{figure*}[!t]
\centering
\includegraphics[width=\linewidth]{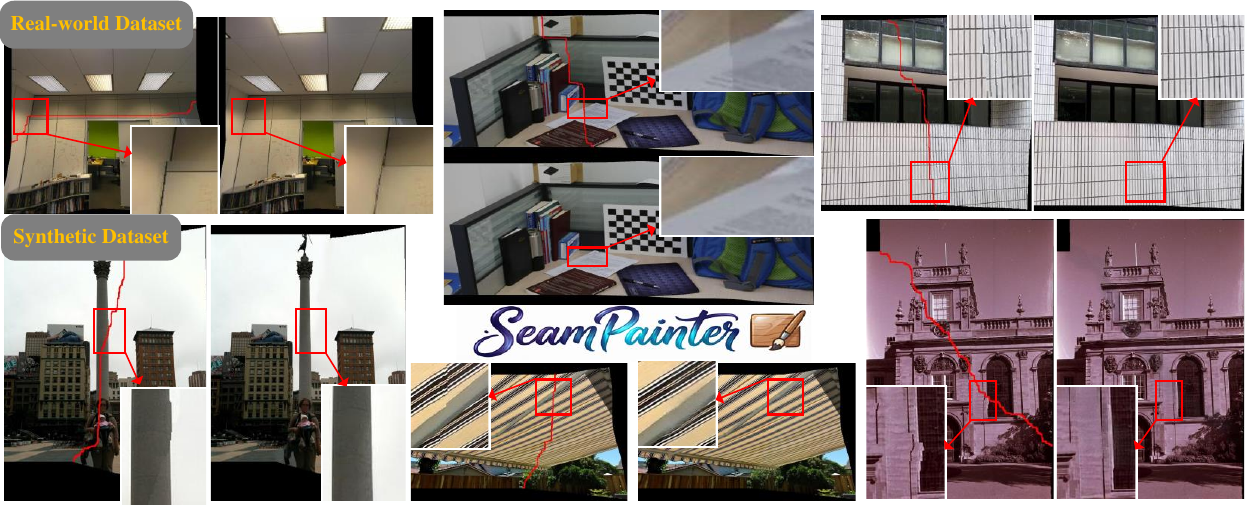}
\vspace{-0.5cm}
\caption{We propose SeamPainter for seam defect restoration, which effectively mitigates artifacts such as structure discontinuities and color inconsistencies inherent in existing stitching patterns. Images with seam markings display the output from UDIS2~\cite{nie2023parallax} or synthetic data, while those without markings show the result after SeamPainter processing.}
\label{fig:first}
\end{figure*}

Image stitching, a core technology in computer vision, aims to render images captured from multiple viewpoints into a high-fidelity panoramic image with a wide field-of-view. It has been widely applied in scenarios such as autonomous driving, virtual reality, and remote sensing mapping. The core process comprises two key stages: image alignment~\cite{jiang2023multi,liang2025chatstitch,chen2016natural,Jin_2025_ICCV,Jia_2021_CVPR,Zhu_2025_ICCV_EDFFDNet,brown2007automatic1,chen2024seamless3,nie2023parallax,gao2011dhw5,zhang2022image6,fu2023image,liao2025mowa,Darmon_2022_CVPR,QIN2025113466} and composition~\cite{jiang2022towards,agarwala2004interactive17,herrmann2018object8,kwatra2003graphcut9,li2018perception10,liao2019quality11,zhang2016multi12}. Among these, seam-cutting is a classic solution for eliminating parallax artifacts in the composition stage. Its core idea is to find an optimal seam in the overlapping regions of aligned images and blend them along it to achieve a smooth transition and minimize visual discontinuities.

Although seam-cutting technology has become mature, it still faces non-negligible challenges in complex real scenes, such as sparse textures, sudden illumination changes, and large parallax. Existing studies~\cite{kwatra2003graphcut9,gao2013driven13,li2024automatic14} point out that the effectiveness of seam-cutting highly relies on initial alignment accuracy. We further observe a fundamental issue in real-world stitching: Even with high-quality preliminary alignment and an optimally identified seam, the resulting image may still exhibit two typical defects: global color fluctuation and local structural misalignment along the seam. These defects together produce noticeable artifacts, compromising the visual consistency of the stitched image.

To address these issues, existing approaches generally fall into two categories. The first~\cite{liao2025LPAM15} attempts to correct alignment errors through local alignment compensation, indirectly improving seam quality. The second~\cite{kwatra2003graphcut9,li2018perception10,liao2019quality11} refines the seam selection process itself, for example, by designing more sophisticated energy functions or choosing the optimal seam from multiple alignment candidates. However, these methods fundamentally remain within the traditional ``alignment optimization + seam selection'' framework. They either depend on dense feature matching, which limits robustness, or require adjusting alignment and re-running seam-cutting. Consequently, they cannot directly eliminate defects that already exist in the seam regions, failing to address the core issue of residual visual conflicts even after an optimal seam has been determined.

To overcome this limitation, we move beyond the traditional framework and reformulate the image stitching task into a novel Stitch-and-Repair paradigm. In contrast to conventional methods that require adjusting alignment or re-searching for a better seam, we propose to directly conduct high-fidelity inpainting around the cutting seam, which fundamentally eliminates potential defects caused by seam cutting. However, existing stitching datasets, which are designed primarily for evaluating alignment accuracy, lack the fine-grained annotations required for seam-specific defects. To alleviate data scarcity and enable the proposed Stitch-and-Repair paradigm, we construct a synthetic dataset, named SynSeam, by simulating real-world defect characteristics such as global color fluctuation and local structural misalignment.

\IEEEpubidadjcol

Based on this dataset, we propose SeamPainter, a generative seam reconstruction model that adaptively restores low-quality seam regions, particularly eliminating potential visual defects(Fig.~\ref{fig:first}). 
 Unlike existing generative stitching models such as SRStitcher~\cite{xie2024SRStitcher20} and RDIStitcher~\cite{xie2024RDIStitcher23}, SeamPainter confines generation to the seam neighborhood. Our region-aware perceptual evaluation shows that this local strategy introduces fewer input-inconsistent changes within the intended restoration region, thereby reducing the risk of hallucination.
Built upon a pretrained multimodal large language model (MLLM), SeamPainter incorporates a hierarchical fine-grained processing mechanism for seam defects, enabling the model to accurately reconstruct seam content while further reducing the introduction of hallucinations. Concretely, we introduce a hierarchical enhancement mechanism in the latent space to prioritize high-defect regions at the feature level, while designing a hierarchically weighted loss that applies a stronger penalty to more challenging defects at the constraint level. 
To leverage the rich prior knowledge encoded in the MLLM, we fine-tune the pretrained model using LoRA~\cite{hu2022lora16} and provide a task-specific text prompt as auxiliary conditioning for seam inpainting.
During inference, SeamPainter can directly take the output of any seam-cutting algorithm without further content alignment or seam search, offering a ``plug-and-play'' solution for high-fidelity seam restoration. We summarize the main contributions as follows:

\begin{itemize}
    \item We reformulate the image stitching task into a novel Stitch-and-Repair paradigm and propose a generative seam reconstruction model to adaptively restore low-quality seam regions, which attempts to fundamentally eliminate potential seam defects.
    \item We construct a synthetic dataset named \textit{SynSeam}, which elaborately simulates real-world stitching defects (e.g., structural misalignment and color fluctuation) around seams to facilitate targeted model training.
    \item Extensive experiments on multiple mainstream image stitching datasets demonstrate that our proposed \textit{SeamPainter} model achieves significant performance gains in refining seam-cutting results.
\end{itemize}

\section{Related work}

We focus on two research directions most relevant to our work: seam-cutting strategies in image stitching and generative inpainting techniques for visual defect removal.
\label{gen_inst}
\subsection{Seam-Cutting for Image Stitching}
Seam cutting~\cite{kwatra2003graphcut9,gao2013driven13,li2024automatic14} is a dominant solution in the composition stage of image stitching. It formulates seam selection as an energy minimization problem, typically solved by optimization algorithms. Since Agarwala, et al.~\cite{agarwala2004interactive17} first applied this technique to create ``digital photomontages'', numerous studies have focused on refining the energy function for better seam selection.

Traditional methods improve the energy function by integrating multi-dimensional visual cues. For instance, Zhang, et al.~\cite{zhang2014parallax18} incorporated alignment errors and color differences to prevent the splitting of misaligned pixels that have similar colors. Li and Liao~\cite{li2018perception10} introduced perceptually aligned metrics, such as sigmoid-metric color difference and saliency weights, to address the non-linearity of human perception. Herrmann, et al.~\cite{herrmann2018object8} further added object-aware constraints to protect salient objects from being cropped or duplicated. In addition to energy function design, iterative optimization strategies~\cite{lin2016seagull} have been explored. Liao, et al.~\cite{liao2019quality11}, for example, proposed an iterative framework based on pixel-level seam quality evaluation, searching for the optimal cutting seam under the most suitable alignment condition.

The rise of deep learning has led to the development of end-to-end seam-cutting frameworks. Dai, et al.~\cite{dai2021edge19} redefined the task as image blending and designed an edge-guided network to regress blending weights. Based on this, Nie, et al.~\cite{nie2023parallax} reformulated this mask prediction paradigm with unsupervised learning. In contrast to supervised approaches, the masks predicted by their unsupervised method produce smoother transitions around the seam, which helps mitigate color discrepancies.

Despite these advancements, both traditional and learning-based methods share a fundamental limitation: they focus on selecting the best possible path from pre-aligned images rather than restoring inevitable defects in the seam regions. In complex real-world scenarios where perfect alignment is unattainable, obtaining a theoretically perfect seam is challenging. Consequently, the stitched results often suffer from structural misalignment and color fluctuations, leading to visual conflicts. Existing post-processing techniques, such as local alignment compensation, still rely on geometric feature matching and cannot fundamentally resolve these issues.

\subsection{Generative Inpainting for Image Stitching}
Image inpainting~\cite{LIU2025129749,Dong_2022_CVPR,Zhang_2025_ICCV,Zhu_2025_ICCV,Fu_2025_ICCV,Chen_2025_ICCV} aims to fill missing or defective regions with visually coherent content. Recently, it has been adopted in image stitching to overcome the limitations of traditional methods. SRStitcher~\cite{xie2024SRStitcher20} pioneered an inpainting-based stitching framework by integrating fusion and rectangling into a unified pre-trained generative model, eliminating the need for task-specific training. However, its heavy reliance on the pre-trained model's inherent capabilities leads to conservative fusion strategies and poor generalization in challenging scenarios.

Reference-driven generative inpainting~\cite{Mirzaei_2023_ICCV,li2022reference,liu2025corrfill,Tsai_2025_ICCV}, a crucial subfield, leverages content from reference images to guide defect restoration. It offers new insights for seam optimization, but does not have comprehensive training pipelines and validation. More recent works, such as LeftRefill~\cite{cao2024leftrefill21}, have optimized input-output strategies for reference-driven inpainting. However, their designs are not tailored to address the specific defects—namely, the combination of structural misalignment and color fluctuation—found in seam-cutting results.
Compared with them, our work fills this gap by proposing a novel generative construction paradigm specifically designed for seam-cutting outputs.

\section{Methodology}
\label{headings}

\begin{figure*}[!t]
\centering
\includegraphics[width=\linewidth]{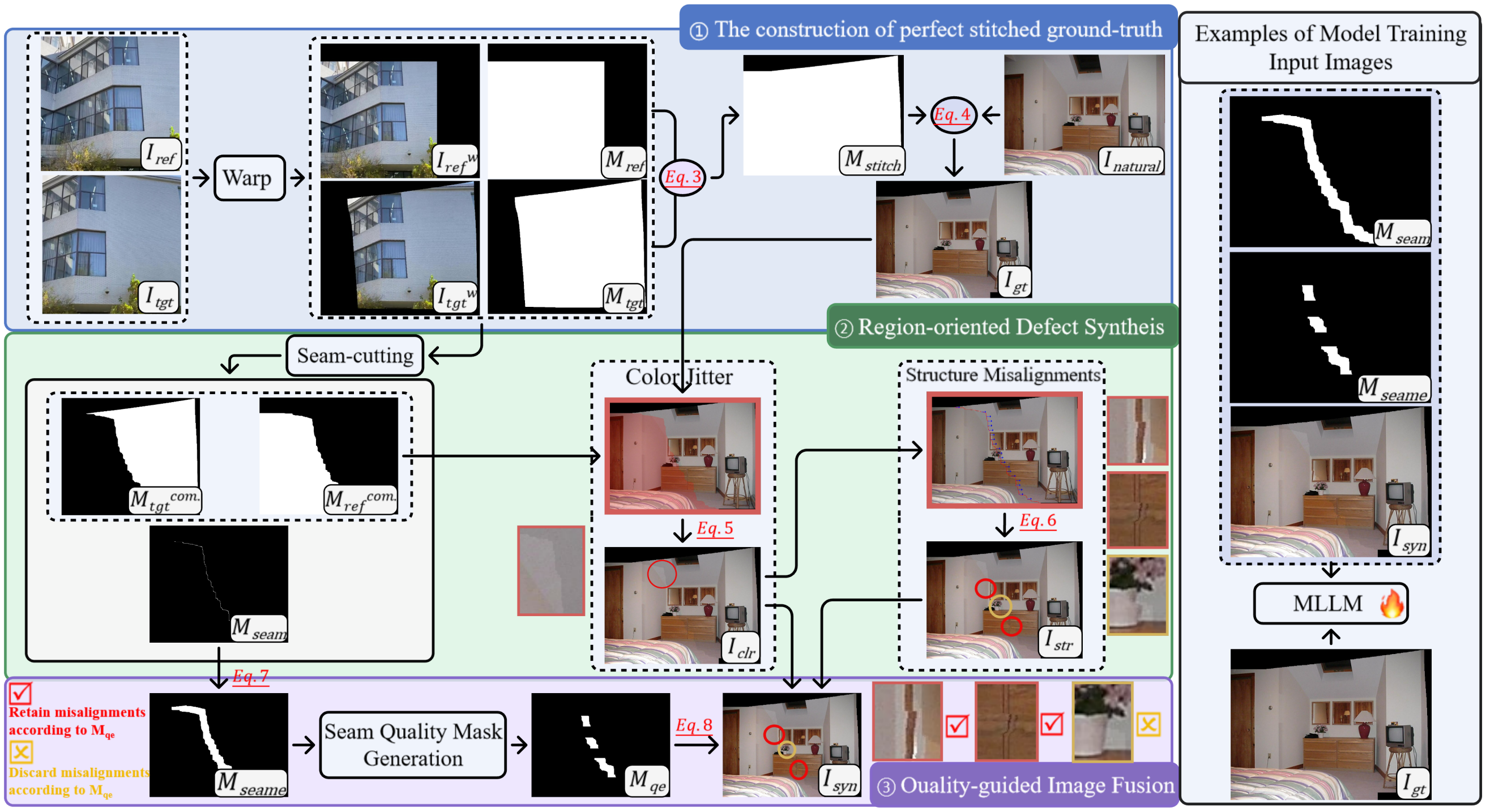}
\vspace{-0.9cm}
\caption{We take three steps to build the SynSeam dataset: the construction of perfect stitched ground-truth, region-oriented defect synthesis, and quality-guided image fusion. A quadruple sample is displayed on the far right.}
\label{fig:dataset}
\end{figure*}

\subsection{Problem Reformulation}
Most image stitching pipelines typically consist of two key steps: geometric alignment and seam-cutting. 
They hold the hypothesis that, given reasonable alignment, a valid artifact-free seam exists within the overlapping regions. However, this assumption does not hold in theory, nor can the handcrafted energy functions for seam cutting capture the full complexity of real-world scenes. Therefore, in complex scenarios involving large parallax, uneven illumination, or sparse textures, the visual artifacts inevitably appear along the seam.

To address this, we reformulate the image stitching task as a \emph{Stitch-and-Repair} paradigm. Given a reference image and a target image $I_{\text{ref}},I_{\text{tgt}}$, we first represent the traditional stitching process as follows:
\begin{equation}
I_{\text{stitch}} = \mathcal{F}_{\text{stitch}}(I_{\text{ref}}, I_{\text{tgt}}),
\end{equation}
where $\mathcal{F}_{\text{stitch}}(\cdot,\cdot)$ includes both registration and seam-cutting.

As described above, this pipeline is not guaranteed to fully eliminate visual artifacts. We therefore introduce a subsequent mask-guided generative inpainting task that reconstructs the regions around the cutting seam, which directly eliminates the visual conflicts while preserving the original seam positions. The proposed paradigm is described as:
\begin{equation}
I_{\text{s}} = F_\theta \left( \mathcal{F}_{\text{stitch}}(I_{\text{ref}}, I_{\text{tgt}}), M_{\text{seam}} \right),
\label{eq:Is1}
\end{equation}
where $M_{\text{seam}}$ is a binary mask that indicates the seamline. $F_\theta(\cdot,\cdot)$ is our proposed generative model. Different from traditional paradigms, this plug-and-play model can directly repair defects via a generative mode without further content alignment or seam search.

\subsection{Construction of SynSeam Dataset}
\label{sec:branch}
To train a generative model that accurately repairs real seam artifacts, we need to build a dedicated synthetic dataset named SynSeam. 
Given a real-world stitched result, directly re-rendering its visual artifacts is the most straightforward approach, but the resulting ground truth would inevitably constrain the trained model’s performance by the annotation method. To break this limitation, we instead take the opposite approach: starting from perfect stitched images, we simulate the global color fluctuations and local structural misalignments that occur in real-world seam-cutting results.

\subsubsection{Construction of Perfect Stitched Ground-truth}
As illustrated in Fig.~\ref{fig:dataset}, having $I_{\text{ref}}$ and $I_{\text{tgt}}$ from the UDIS-D~\cite{nie2021unsupervised} dataset, we first leverage a warping algorithm (\textit{e.g.}, APAP~\cite{zaragoza2013apap}) to obtain its warped results ($I^w_{\text{ref}},I^w_{\text{tgt}}$) and corresponding masks ($M_{\text{ref}}, M_{\text{tgt}}$). Then we obtain the stitched mask $M_{\text{stitch}}$ as:
\begin{equation}
M_{\text{stitch}} = M_{\text{ref}} + M_{\text{tgt}} - M_{\text{ref}}\odot M_{\text{tgt}},
\end{equation}
where $\odot$ represents the pixel-wise multiplication. $M_{\text{stitch}}$ is also a binary mask indicating the valid stitched regions. Then we randomly select a natural image $I_{natural}$ from other datasets~\cite{zhou2017scene} and scale $M_{\text{stitch}}$ to align the resolution. A perfect stitched ground-truth can be obtained by:
\begin{equation}
I_{\text{gt}} = I_{\text{natural}} \odot M_{\text{stitch}}.
\end{equation}

\subsubsection{Region-oriented Defect Synthesis}
After obtaining the clean stitched target, we apply two seam-cutting algorithms, dynamic programming (DP)~\cite{DP1998} and Graph-cut~\cite{kwatra2003graphcut9}, to the APAP-warped image pairs~\cite{zaragoza2013apap} and their corresponding stitching masks, thereby generating the composition masks $M_{\mathrm{com}}^{\mathrm{ref}}$ and $M_{\mathrm{com}}^{\mathrm{tgt}}$, together with the corresponding seam mask $M_{\mathrm{seam}}$. For each source sample, the stitching mask, seam mask, and associated masks are stored and sampled jointly to preserve their geometric consistency. During SynSeam construction, each paired mask sample is randomly combined with a natural image, thereby increasing the diversity of scene content, textures, and seam geometries.

\noindent\textbf{Color Discontinuity:}
One of the prominent defects in real-world stitched results is the global color discrepancy alongside the cutting path $M_{\text{seam}}$. This inconsistency typically arises from illumination differences caused by distinct shooting angles of $I_{\text{ref}}$ and $I_{\text{tgt}}$. We simulate such defects by applying color augmentation to the composition region of the reference view in $I_{\text{gt}}$:
\begin{equation}
I_{\text{clr}} = \text{ColorAug}(I_{\text{gt}} \odot M_{\text{ref}}^{\text{com.}}) + I_{\text{gt}} \odot M_{\text{tgt}}^{\text{com.}},
\end{equation}
where ColorAug($\cdot$) applies random perturbations to brightness, contrast, and hue, with each attribute independently shifted by a factor within $[0.9, 1.1]$ of its original value. The magnified region in Fig.~\ref{fig:dataset} demonstrates some simulated results, which closely approximate real-world illumination variations.
Although this augmentation does not explicitly model spatially varying photometric degradation, SeamPainter still produces visually reasonable results on the real-world dataset used in our experiments, as shown in Fig~\ref{fig:inpainting_tra_result}.

\noindent\textbf{Structural Misalignment:}
Another common defect in real-world stitched images is local structural misalignment near the seam, which occurs when the cutting seam passes through imperfectly aligned overlapping regions. 
We simulate such misalignment by first performing row-wise horizontal stretching of neighboring pixels on the color-augmented image $I_{\text{clr}}$, and then truncating the result along the seam.
Concretely, for each row $r$, we extract a $p$-pixel strip left to the seam as a whole structural patch, and stretch it horizontally by a random factor $\alpha^r\in[\alpha^r_{_{\text{min}}}, \alpha^r_{_{\text{max}}}]$,where $\alpha^r_{\text{max}}$ and $\alpha^r_{\text{min}}$ are empirically set to $1.3$ and $1.1$, respectively.  
Denoting $c$ as the column index, we can obtain the pixel values of the structure-augmented image $I_{\text{str}}$ as follows:
\begin{equation}
I_{\text{str}}(r,c) =
\begin{cases}
I_{\text{clr}}(r,s_r-p+\frac{(c-s_r)}{\alpha^r}), & c\in[s_r - p,s_r], \\
I_{\text{clr}}(r,c), & \text{otherwise},
\end{cases}
\end{equation}
where $s_r$ is the seam’s column position in row $r$. If $\frac{c - s_r}{\alpha^r}$ is not an integer, we use bilinear interpolation on $I_{\text{clr}}$ to assign the pixel value to the stretched image. After that, the resulting $I_{\text{str}}$ exhibits both color jitter and structural misalignment.Training also includes $90^{\circ}$ rotation augmentation, which converts horizontal perturbations into vertical ones and thus covers both principal image axes.
Nevertheless, the degradation modes in SynSeam do not cover the full diversity of real-world artifacts, resulting in a synthetic-to-real distribution gap. Despite this limitation, SeamPainter still achieves visually satisfactory results on the real-world dataset used in our experiments, as shown in Fig~\ref{fig:inpainting_tra_result}.
Overall, our local defect synthesis focuses on modeling residual errors around the final seam rather than reproducing the deformation errors introduced by upstream warping.

\subsubsection{Quality-guided Image Fusion}
In real-world stitched images, structural misalignment near the seam is typically regional rather than global, as seam-cutting tends to lie within well-aligned regions.
To further simulate this observation, we design seam quality mask $M_{\text{qe}}$ to refine the artificial seam defects.
Before generating $M_{\text{qe}}$, we first define the expanded seam mask $M_{\text{seame}}$ from $M_{\text{seam}}$ as:
\begin{equation}
M_{\text{seame}} = \mathrm{T}(\left(M_{\text{seam}} * K\right)^{15})\odot M_{\text{stitch}},
\label{eq:seame}
\end{equation}
where $*$ denotes convolution with a $3 \times 3$ all-ones kernel, the superscript $^{15}$ indicates repeating 15 times, and $\mathrm{T}(\cdot)$ thresholds all elements to the range $[0, 1]$ with a threshold of $0.1$. 

Then we generate the seam quality mask $M_{\text{qe}}$ with a top to down row-wise random labeling strategy. 
For each row along the seam, we randomly decide whether to start a misaligned segment; if so, we mark a consecutive block of rows with a random length $L$ (relative to the image height). More specifically, in $M_{\text{qe}}$, we define marked rows as structurally misaligned regions, while unmarked rows are subject solely to color jitter degradation.
Guided by this quality mask, we fuse $I_{\text{clr}}$ and $I_{\text{str}}$ to obtain the final synthetic stitched image:
\begin{equation}
I_{\text{syn}} = I_{\text{str}} \odot M_{\text{qe}} + I_{\text{clr}} \odot (1 - M_{\text{qe}}),
\end{equation}
which simultaneously simulates global color discontinuities and local structural misalignment that may occur in real-world scenarios.

\noindent\textbf{Quadruple Sample:}
Through the above three-stage construction process, we obtain the quadruple sample $(I_{\text{syn}},\ M_{\text{seame}},\ M_{\text{qe}},\ I_{\text{gt}})$, with which the model can learn to reconstruct $I_{\text{gt}}$ from $I_{\text{syn}}$ under the conditional guidance of $M_{\text{seam}}$ and $M_{\text{qe}}$. Notably, in practical stitching, \( M_{\text{seam}} \) and \( M_{\text{qe}} \) can be easily obtained directly from the seam-cutting algorithm without additional cost.

\subsection{SeamPainter}
\label{sec3_3}
\subsubsection{Overview Architecture}

\begin{figure*}[ht]
\centering
\includegraphics[width=\linewidth]{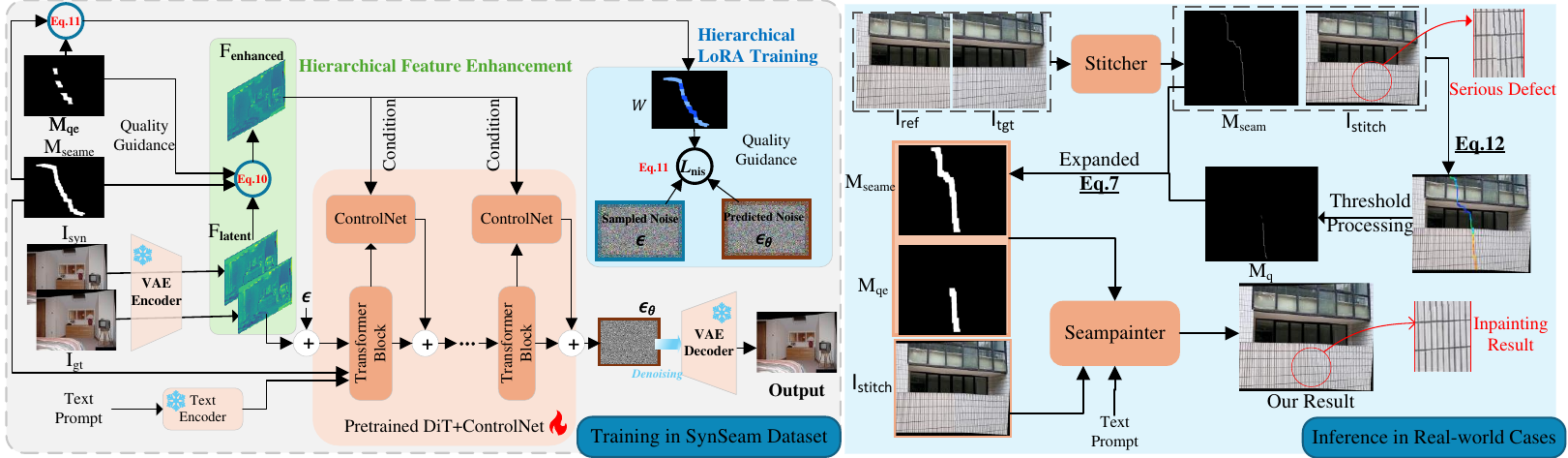}
\caption{Overview of SeamPainter: The training framework on SynSeam(left) and the inference framework on the real-world dataset(right).}
\label{fig:Seampainter}
\end{figure*}

Given $I_{\text{syn}}$, $M_{\text{seame}}$, and $M_{\text{qe}}$, our goal is to reconstruct regions with visual artifacts in the stitched image via a generative model. It outputs a high-quality artifact-free result $I_s$, which approximates the perfectly stitched ground-truth $I_{\text{gt}}$ as closely as possible. Based on the organization of the SynSeam dataset, Eq.~\ref{eq:Is1} can be rewritten as:
\begin{equation}
I_s = F_\theta\left(\mathcal{F}_{\text{stitch}}(I_{\text{ref}}, I_{\text{tgt}}), M_{\text{seame}}, M_{\text{qe}}\right).
\label{eq:reformulation}
\end{equation}

SeamPainter is built upon Qwen-Image-Blockwise-ControlNet-Inpaint~\cite{qwen_image_blockwise_controlnet_inpaint}, which leverages a DiT diffusion model as the backbone and integrates block-wise ControlNet. Specifically, it injects conditions into the output features of each DiT layer through a block-wise ControlNet, achieving accurate region-aware inpainting. Compared with the baseline model, SeamPainter introduces two key improvements. First, when constructing the ControlNet input, we preserve the original image content within the mask regions instead of clearing it, enabling the model to always carry out inpainting with reference to real content. Second, to further guide the model to focus on high-defect regions, we design a hierarchical feature enhancement mechanism in the VAE latent space based on $M_{\text{seame}}$ and $M_{\text{qe}}$. As shown in Fig.~\ref{fig:Seampainter}, after encoding the image into latent features, we downsample these masks to match the latent resolution and apply differentiated enhancement to different regions. For regions inside $M_{\text{seame}}$ but not belonging to $M_{\text{qe}}$, we apply a lower degree of feature enhancement to ensure smooth color transition; for high-defect regions within $M_{\text{qe}}$, we apply stronger feature enhancement, allowing the model to prioritize regions with severe structural misalignment at the encoding stage. 
The enhanced features are passed to the block-wise ControlNet for spatial conditioning, guiding the inpainting process to prioritize structural recovery in high-defect regions while preserving content consistency elsewhere. It effectively achieves a balance between structural accuracy and visual naturalness in the final output and can be formulated as:
\begin{equation}
F_{\text{enhanced}} = F_{\text{latent}} \odot \left[ \beta_1  (M_{\text{seame}} - M_{\text{qe}}) + \beta_2  M_{\text{qe}} + 1 \right],
\end{equation}
where $F_{\text{latent}}$ denotes the latent features encoded by VAE. 
The enhancement coefficients are fixed at $\beta_1=1.05$ for $M_{\mathrm{seame}}-M_{\mathrm{qe}}$ and $\beta_2=1.10$ for $M_{\mathrm{qe}}$. These mild values distinguish the two defect levels without over-amplifying the conditional features, which can otherwise cause blurred restoration.
The constant $1$ encourages that non-enhanced regions (outside $M_{\text{seame}}$) remain unchanged, preventing unnecessary interference with the original image content.

\subsubsection{Hierarchical LoRA Training}
To enable SeamPainter to adaptively perform differentiated inpainting on seam regions with varying defect levels while preserving the generalization ability of the pre-trained model, we design a quality-guided hierarchical supervision strategy combined with LoRA. The training process is conducted based on the constructed SynSeam dataset, where each sample consists of an image quadruple $(I_{\text{syn}}, M_{\text{seame}}, M_{\text{qe}}, I_{\text{gt}})$and a task-specific text prompt $P$.

To achieve differentiated constraints on regions with different defect levels, we design a quality-guided hierarchical objective function as follows:
\begin{equation}
\begin{aligned}
L = \mathbb{E}_{t, \epsilon} &\left[ \left\| \epsilon - \epsilon_\theta(z_t, t, I_{\text{syn}}, M_{\text{seame}}, M_{\text{qe}}, P) \right\|_2^2 \odot \mathrm{W}\right], \quad\text{where}\\
&\mathrm{W} =  \lambda_1 \cdot (M_{\text{seame}} - M_{\text{qe}}) + \lambda_2 \cdot M_{\text{qe}},
\end{aligned}
\end{equation}
where $\epsilon$ is the random noise added to the latent space, $z_t$ is the noisy latent feature at time step $t$, and $\epsilon_\theta$ is the noise prediction network of the DiT model. 
We set $\lambda_1=1.0$ and $\lambda_2=1.5$ for the low- and high-defect regions, respectively. The $1.5{:}1$ ratio strengthens supervision for structural defects while preventing the high-defect region from dominating optimization.

During training, we adopt LoRA fine-tuning to mitigate the issues of excessive GPU memory consumption and catastrophic forgetting associated with full-model fine-tuning. We freeze the pretrained model and introduce a small amount of low-rank adaptation parameters in DiT~\cite{peebles2023scalable} and ControlNet~\cite{zhang2023controlnet}. This not only reduces the training cost with a large margin but also effectively preserves the generalization prior of the pre-trained model, enabling quick adaptation to our seam inpainting task.

\begin{figure*}[ht]
\centering
\includegraphics[width=\linewidth]{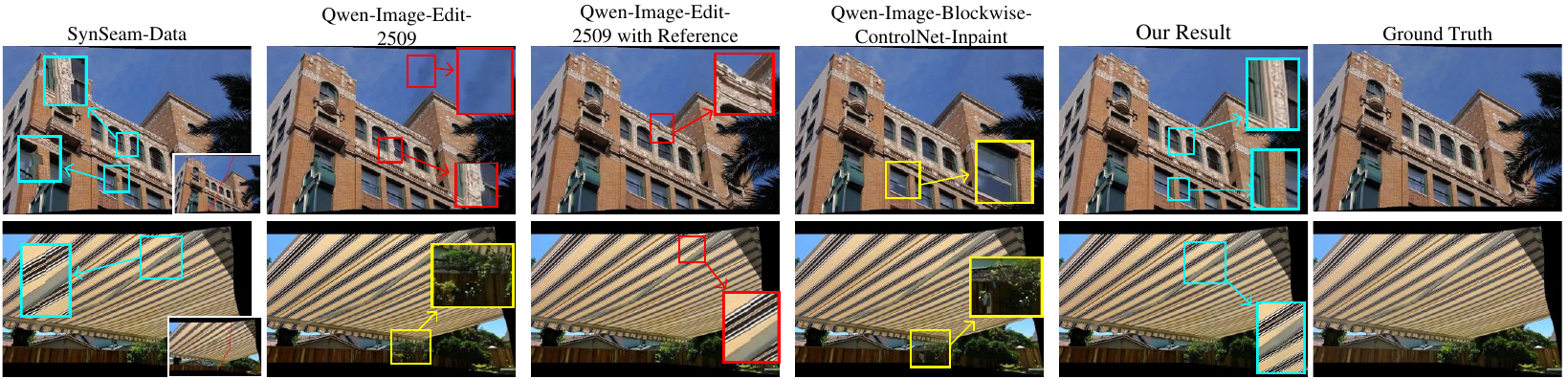}
\vspace{-0.5cm} 
\caption{Qualitative inpainting comparison on the SynSeam dataset. The blue boxes represent synthetic defects in the input and the corresponding inpainting results by SeamPainter. The red and yellow boxes respectively represent incomplete inpainting and hallucination introduction in the results generated by the comparison model.}
\label{fig:inpainting_syn_result}
\vspace{-0.3cm}
\end{figure*}

\begin{figure*}[ht]
\centering
\includegraphics[width=\linewidth]{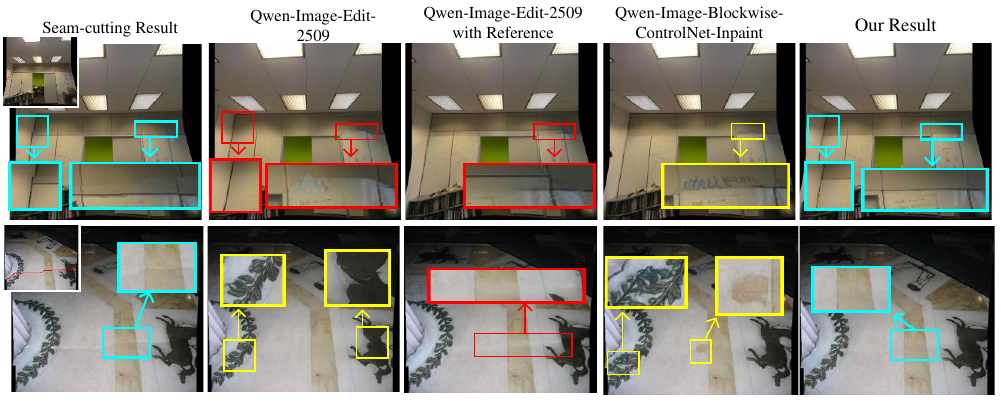}
\vspace{-0.8cm} 
\caption{Qualitative inpainting comparison on real-world dataset.}
\label{fig:inpainting_tra_result}
\end{figure*}

\begin{table}[t]
  \centering
  \caption{Quantitative inpainting comparison on SynSeam.}
  \label{tab:synseam_quant}
  \scalebox{0.84}{
  \begin{tabular}{lccc}
    \toprule
    Method & RMSE $\downarrow$ & PSNR $\uparrow$ & SSIM $\uparrow$ \\
    \midrule
    Qwen-Image-Edit-2509 & 0.134 & 18.511 & 0.540 \\
    Qwen-Image-Edit-2509 with reference & 0.087 & 22.250 & 0.665 \\
    Qwen-Image-Blockwise-ControlNet-Inpaint & 0.137 & 17.977 & 0.542 \\
    SeamPainter (Ours) & \textbf{0.072} & \textbf{23.536} & \textbf{0.757} \\
    \bottomrule
  \end{tabular}
  }
\end{table}

\begin{table*}[t]
  \centering
  \caption{Quantitative inpainting comparison on traditional datasets. We use SIQS to evaluate the comprehensive performance.}
  \label{tab:inapinting_siqs}
  \resizebox{1.0\linewidth}{!}{
  \begin{tabular}{lccccc}
    \toprule
    Method & Seam Visibility $\uparrow$ & Color Consistency $\uparrow$ & Geometric Distortion $\uparrow$ & Content Clarity $\uparrow$ & Average $\uparrow$ \\
    \midrule
    Qwen-Image-Edit-2509 & 4.549 & 5.471 & 3.587 & 6.936 & 5.136 \\
    Qwen-Image-Edit-2509 with reference & 4.307 & 5.997 & 4.435 & 6.794 & 5.383 \\
    Qwen-Image-Blockwise-ControlNet-Inpaint & 4.761 & 5.872 & 3.414 & 7.019 & 5.267 \\
    SeamPainter (Ours) & \textbf{5.171} & \textbf{6.258} & \textbf{4.536} & \textbf{7.057} & \textbf{5.756} \\
    \bottomrule
  \end{tabular}
  }
\end{table*}

\begin{table*}[t]
\centering
\caption{User preference study results.A represents the stitching results obtained by combining various existing advanced warping methods with seam-cutting methods; B represents the results of each combination after being processed by SeamPainter.}
\label{tab:user_study}
\renewcommand{\arraystretch}{1.2}
\begin{tabular}{lcccccc}
\toprule
\multirow{2}{*}{User Preference}
& APAP+DP
& APAP+Graph-cut
& APAP+LPAM
& REW+Graph-cut
& UDIS2+Graph-cut
& StabStitch2+Graph-cut
\\
\cmidrule(lr){2-7}
& + SeamPainter
& + SeamPainter
& + SeamPainter
& + SeamPainter
& + SeamPainter
& + SeamPainter
\\
\midrule
Prefer A & 6.5\% & 5.6\% & 11.4\% & 5.1\% & 13.9\% & 14.5\% \\
Prefer B(Ours) & \textbf{85.9\%} & \textbf{86.2\%} & \textbf{82.8\%} & \textbf{84.6\%} & \textbf{80.4\%} & \textbf{80.8\%} \\
No Preference & 7.6\% & 8.2\% & 5.8\% & 10.3\% & 5.7\% & 4.7\% \\
\bottomrule
\end{tabular}
\end{table*}

\subsubsection{Real-world Inference}
During real-world inference, the proposed pipeline follows a stitch-and-repair paradigm, as illustrated in Fig.~\ref{fig:Seampainter}(right).

In the stitching stage, it takes $I_{\text{ref}},I_{\text{tgt}}$ as input and carries out standard stitching operations, including geometric alignment and seam cutting. 
This yields the initial stitched image $I_{\text{stitch}}$ along with the corresponding seam mask $M_{\text{seam}}$.

In the repair stage, we first calculate the quality mask $M_{\text{qe}}$ that distinguishes the degrees of defect along the seam. Unlike the synthetic data construction where $M_{\text{qe}}$ is generated via artificial synthesis, in real-world inference, we compute it directly from the stitching result. Specifically, we evaluate each pixel along the seam using the Structural Similarity (SSIM) between corresponding local patches extracted from the warped reference $I_{\text{ref}}^w$ and target $I_{\text{tgt}}^w$ images. The quality score for seam pixel $p_i$ is defined as:
\begin{equation}
Q(p_i) = 1 - \mathrm{SSIM}\left(\mathrm{P}(I_{\text{ref}}^w, p_i), \mathrm{P}(I_{\text{tgt}}^w, p_i)\right),
\end{equation}
where $\mathrm{P}(\cdot,\cdot)$ and $\mathrm{SSIM}(\cdot,\cdot)$ represent the operations of extracting an image patch and calculating SSIM, respectively. Given that SSIM is relatively robust to illumination variations, we observe that structural misalignment typically yields higher quality scores than color change. Following LPAM~\cite{liao2025LPAM15}, we employ a two-stage adaptive assessment of the seam-quality scores. A global assessment first determines whether the seam contains prominent local structural discrepancies relative to its overall error distribution. If no such discrepancy is detected, $M_{\mathrm{qe}}$ is left empty; otherwise, Otsu's method adaptively separates the high-error seam segments and marks them in $M_{\mathrm{qe}}$. The mask is subsequently dilated using the same expansion operation as in Eq.~\ref{eq:seame}. Meanwhile, the seam mask $M_{\mathrm{seam}}$ is similarly expanded to generate $M_{\mathrm{seame}}$, covering the full region to be reconstructed. The dilated quality mask is finally restricted to $M_{\mathrm{seame}}$.

With \(I_{\text{stitch}}\), \(M_{\text{seame}}\), \(M_{\text{qe}}\), and a fixed task-specific text prompt as inputs, the fine-tuned SeamPainter model conducts generative inpainting to produce the final result. The output not only eliminates structural misalignments and color fluctuations at their source, but also ensures a smooth transition between the reconstructed regions and the original non-seam areas. 
Furthermore, SeamPainter can serve as a plug-and-play module for arbitrary image registration and seam cutting workflows, demonstrating improved visual appearance and strong universality.

\begin{figure}[ht]
\centering
\includegraphics[width=\linewidth]{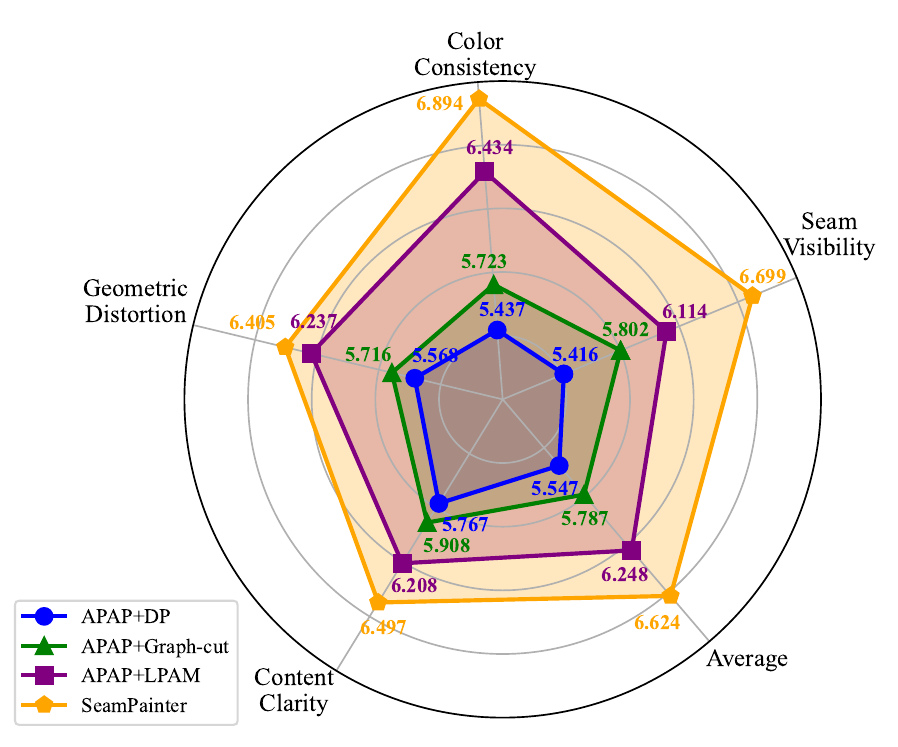}
\vspace{-0.8cm} 
\caption{Radar chart of MICQS metric results. MICQS performs pairwise comparisons between SeamPainter and each baseline method (APAP combined with three seam-cutting algorithms). The result reported for SeamPainter is the average of its scores across all three pairwise comparisons.}
\label{fig:APAP+seam-cutting MICQS}
\end{figure}

\section{Experiment}
\label{section4}


\begin{figure}[ht]
\centering
\includegraphics[width=\linewidth]{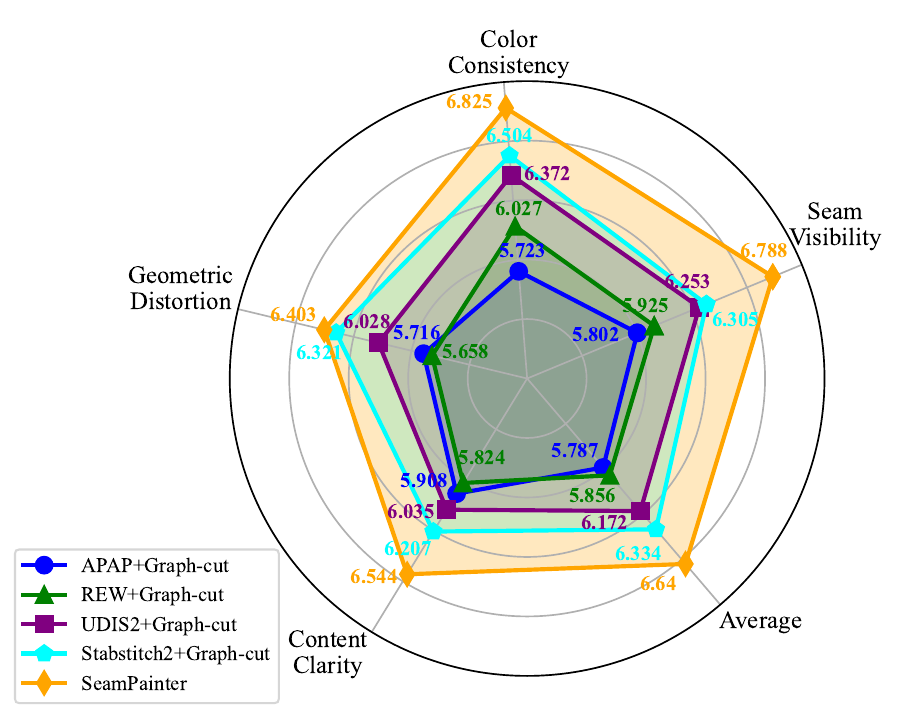} 
\vspace{-0.3cm} 
\caption{Radar chart of MICQS metric results. MICQS performs pairwise comparisons between SeamPainter and each baseline method (the graph-cut combined with four warping algorithms).}
\label{fig:Warping+Graph-cut MICQS}
\end{figure}

\begin{figure}[ht]
\centering
\includegraphics[width=\linewidth]{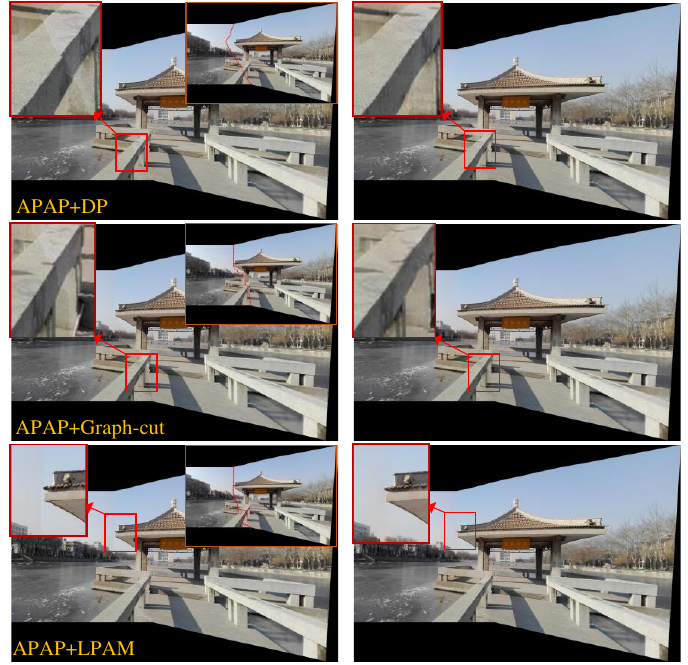}
\caption{Left: The results of APAP and various seam-cutting. Right: The corresponding results by SeamPainter.}
\label{fig:APAP+seam-cutting_result}
\end{figure}

\begin{figure}[ht]
\centering
\includegraphics[width=\linewidth]{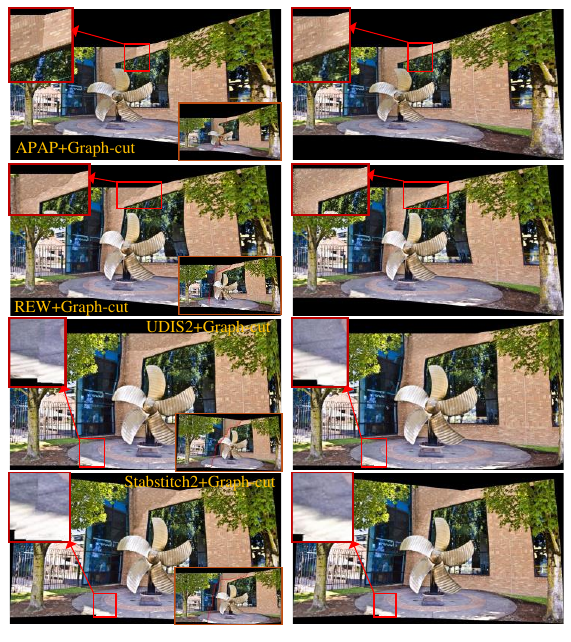}
\vspace{-0.5cm} 
\caption{Left: The results of various warps and graph-cut. Right: The corresponding results by SeamPainter.}
\label{fig:warping+graph-cut_result}
\vspace{-0.5cm}
\end{figure}

\subsection{Experimental Settings}
\textbf{Datasets.}
We adopt synthetic datasets and public real-world datasets to evaluate our solution. The proposed synthetic dataset SynSeam contains 10,123 training samples and 1,865 test samples. All samples are annotated with realistic seam artifacts, including color fluctuations and local structural misalignment, and are organized in quadruplets. The test set is used for quantitative evaluation in inpainting comparison and ablation experiments.
The real-world stitching datasets are collected from several mainstream image stitching works, including APAP~\cite{zaragoza2013apap}, REW~\cite{li2017REW}, SPW~\cite{liao2019SPW} and LPAM~\cite{liao2025LPAM15}.
These datasets cover complex scenarios such as large parallax, sudden illumination changes, and sparse textures. They contain 70 highly representative classic stitching samples, and many subsequent methods (SRStitcher~\cite{xie2024SRStitcher20}, RDIStitcher~\cite{xie2024RDIStitcher23}, PixelStitch~\cite{jin2025pixelstitch}, UDIS2\cite{nie2023parallax}, RopStitch\cite{nie2026robust}, et al.) have used a portion of their data for evaluation. We further process them through different warping and seam-cutting combinations to generate several times the original number of samples, which also verifies our adaptability and generalization.


\noindent\textbf{Evaluation Metrics.}
We evaluate our results from three perspectives: traditional objective metrics, MLLM-assisted metrics and User Preference Study.
On the synthetic dataset with perfect ground-truth, we adopt quantitative metrics including RMSE, PSNR, and SSIM. 
On the real-world datasets, Qwen-3.5-Plus multimodal large model is used for MLLM-assisted evaluation following RDIStitcher~\cite{xie2024RDIStitcher23}, which includes Single-Image Quality Score (SIQS) and Multi-Image Comparative Quality Score (MICQS).
Concretely, both SIQS and MICQS evaluate stitching results across five aspects: seam visibility, color consistency, geometric distortion, content clarity, and overall quality. Each dimension is scored from 0 to 10, with higher scores indicating superior performance. Note MICQS adopts a pairwise comparison mode to evaluate original stitching results against those processed by SeamPainter.

\subsection{Inpainting Comparison Experiments}
In the inpainting comparison, we compare four models to validate the effectiveness of SeamPainter in removing seam artifacts and preserving original contents. The comparative generative solutions include Qwen-Image-Edit-2509~\cite{qwen_image_edit_2509}, Qwen-Image-Edit-2509 with reference guidance~\cite{qwen_image_edit_2509}, Qwen-Image-Blockwise-ControlNet-Inpaint~\cite{qwen_image_blockwise_controlnet_inpaint}, and the proposed SeamPainter. The first model is trained for standard inpainting, the second incorporates a reference image as guidance, and the third additionally adopts a blockwise ControlNet architecture.
We conduct quantitative and qualitative evaluations on both the SynSeam dataset and public real-world stitching datasets.

Quantitative results in Table~\ref{tab:synseam_quant} show that the proposed method outperforms all baseline models in terms of RMSE, PSNR, and SSIM. Qwen-Image-Edit-2509 with reference guidance performs slightly better than the original version but is still inferior to SeamPainter, indicating that general image editing capabilities cannot meet the specific requirements of the seam inpainting task.
Besides, as illustrated in Fig.~\ref{fig:inpainting_syn_result}, we found that all baseline models suffer from varying degrees of generative hallucinations and incomplete restorations on the synthetic test dataset. In contrast, the content constructed by SeamPainter is highly consistent with the ground truth.
Fig.~\ref{fig:inpainting_tra_result} shows a comparison of seam inpainting results on real-world stitched images between SeamPainter and other baseline models, in which SeamPainter maintains better inpainting results and a lower degree of hallucination introduction. To objectively evaluate the real-world performance, we further adopt SIQS metrics to carry out a comprehensive comparison, as shown in Table~\ref{tab:inapinting_siqs}.

\begin{figure*}[ht]
\centering
\includegraphics[width=\linewidth]{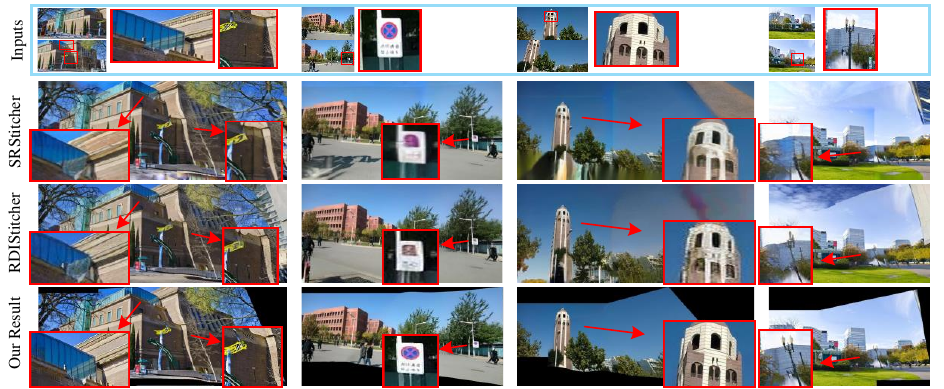}
\vspace{-0.5cm} 
\caption{Comparison of SeamPainter with existing generative stitching results.The hallucinations introduced by the other two generative stitching methods have been magnified.Our result is obtained by APAP~\cite{zaragoza2013apap} + LPAM~\cite{liao2025LPAM15} + SeamPainter.}
\label{fig:srs-rdi}
\end{figure*}

\begin{figure*}[ht]
\centering
\includegraphics[width=\linewidth]{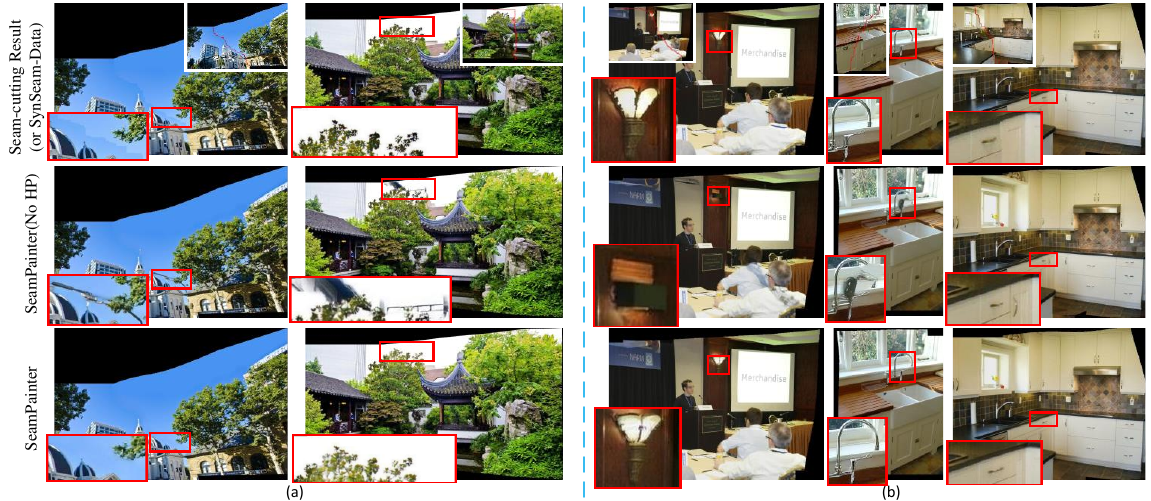}
\vspace{-0.5cm} 
\caption{Comparison of the results of SeamPainter on the traditional dataset(a) and the SynSeam dataset(b) before and after adding hierarchical processing.}
\label{fig:ablation}
\end{figure*}

\subsection{Stitching Comparison Experiments}


In the stitching comparison experiments, mainstream warping methods and seam-cutting methods are combined to verify the generalization ability. The warping methods include APAP~\cite{zaragoza2013apap}, REW~\cite{li2017REW}, UDIS2~\cite{nie2023parallax}, and Stabstitch2~\cite{nie2025stabstitch++}. The seam-cutting approaches include dynamic programming~\cite{su2023dynamic}, graph-cut~\cite{kwatra2003graphcut9}, and LPAM~\cite{liao2025LPAM15}. 
We compare the original stitching results of different combinations with those further processed by SeamPainter.

\textbf{Fixed warping with different seam cutting.}
Here, we fix the warping method as APAP and demonstrate MICQS when combined with different seam-cutting solutions. As shown in Fig.~\ref{fig:APAP+seam-cutting MICQS}, SeamPainter consistently improves the results across various metrics, with the most noticeable improvements in seam visibility and color transitions, highlighting its strong compatibility with different seam-cutting algorithms. The qualitative examples are shown in Fig.~\ref{fig:APAP+seam-cutting_result}, where SeamPainter effectively removes the defects while preserving details.

\textbf{Fixed seam-cutting with different warping methods.}
MICQS results are shown in the radar chart (Fig.~\ref{fig:Warping+Graph-cut MICQS}). SeamPainter achieves varying degrees of improvement across all metrics under all warping methods, which demonstrates its strong restoration capability to both large and small registration errors. We show the qualitative examples in Fig.~\ref{fig:warping+graph-cut_result}, where SeamPainter can correct severe misalignments and optimize subtle color fluctuations, validating its powerful adaptation capability.

\begin{figure}[t]
\centering
\includegraphics[width=\linewidth]{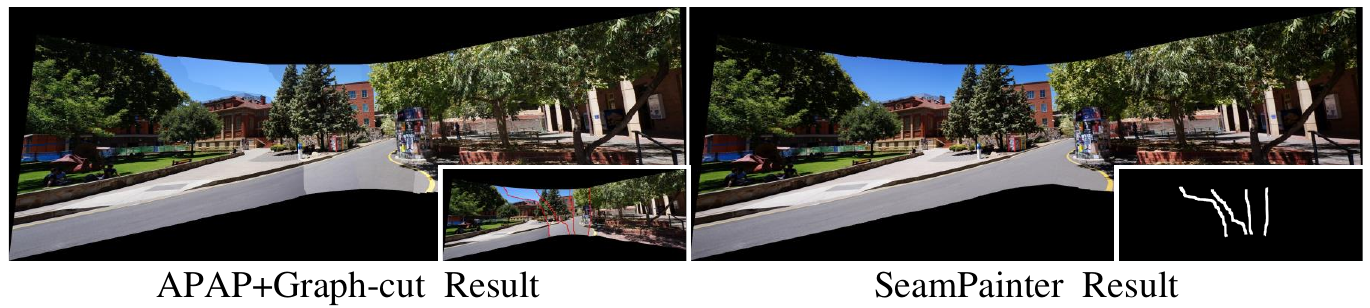}
\vspace{-0.5cm} 
\caption{Example of multi-image stitching result on the ``garden"~\cite{zaragoza2013apap} scene.}
\label{fig:revision_multi_image}
\end{figure}

As show in Fig.~\ref{fig:revision_multi_image} SeamPainter is also applicable to panoramas containing multiple seams: the expanded seam regions and quality masks are merged and processed by the same model without retraining or architectural modification.

We further conducted a blind preference study involving 20 participants, including 10 researchers with experience in computer vision or image processing and 10 non-expert participants. All votes were weighted equally. To standardize the blind evaluation procedure, we developed a dedicated user-study program. For each of the six stitching configurations, the program randomly sampled 50 pairs consisting of an original stitching result and its corresponding SeamPainter-processed result for each participant. Thus, each participant completed 300 pairwise comparisons in total. The two images were anonymized as ``Image 1'' and ``Image 2'' and independently randomized in left--right order, without indicating which image had been processed by SeamPainter. Participants could select ``Prefer Image 1,'' ``No Preference,'' or ``Prefer Image 2.'' As shown in Table~\ref{tab:user_study}, the majority of users consider the results of various method combinations to be better after being processed by SeamPainter.




\subsection{Compared with Generative Solutions}
In this section, we compare SeamPainter with existing generative stitching algorithms, SRStitcher~\cite{xie2024SRStitcher20} and RDistitcher~\cite{xie2024RDIStitcher23}, on traditional datasets. The experimental results are shown in Fig.~\ref{fig:srs-rdi}.
Compared with SeamPainter, existing generative methods such as SRStitcher and RDIStitcher are more prone to introducing hallucinated content.

We further employ region-aware LPIPS, FLIP and FID to quantify the input-inconsistent perceptual changes introduced by each method over the complete test set of 50 real-world samples. As reported in Table~\ref{tab:hallucination_metrics}, SeamPainter achieves the lowest scores for LPIPS, FLIP and FID. These results indicate that, compared with the evaluated generative stitching methods, SeamPainter introduces fewer input-inconsistent perceptual changes within the intended restoration region, thereby reducing the risk of hallucination.
We further combine these metrics with a user study evaluating seam elimination and structural continuity. Participants rate each method on a five-point scale, where 1 indicates the worst and 5 indicates the best seam restoration quality.

\begin{table}[!htbp]
\centering
\caption{Assessment of Hallucination-Induced Perception and Seam Repair Quality}
\vspace{-0.2cm}
\label{tab:hallucination_metrics}
\renewcommand{\arraystretch}{0.9}

\resizebox{\columnwidth}{!}{%
\begin{tabular}{lccccc}
\toprule
\multirow{2}{*}{Method}
& \multicolumn{3}{c}{Visual Changes Caused By Hallucinations (Quantitative)}
& \multicolumn{2}{c}{Quality of Seam Repair (User Study)} \\
\cmidrule(lr){2-4}
\cmidrule(lr){5-6}
& Local LPIPS $\downarrow$
& Local FLIP $\downarrow$
& Local FID $\downarrow$
& Seam Elimination $\uparrow$
& Structural Continuity $\uparrow$ \\
\midrule
\textbf{SeamPainter}
& \textbf{0.1206}
& \textbf{0.1699}
& \textbf{0.2475}
& \textbf{4.38}
& \textbf{4.27} \\
SRStitcher~\cite{xie2024SRStitcher20}
& 0.1564
& 0.1864
& 0.2867
& 3.66
& 3.81\\
RDIStitcher~\cite{xie2024RDIStitcher23}
& 0.1373
& 0.1736
& 0.2748
& 3.75
& 3.93 \\
\bottomrule
\end{tabular}%
}

\end{table}

\vspace{-0.3cm}


\subsection{Ablation Studies}
In the ablation studies, we conduct experiments using the stitching results of APAP and graph-cut along with the SynSeam dataset. By comparing the original model with SeamPainter, we verify the effectiveness of the hierarchical processing strategy (HP). Meanwhile, we also compare the model's performance under different training datasets, such as using only color jitter enhancement (CJ), only structure dislocation enhancement (SD) or with and without text prompts.

Here, we report the most important metrics on the SynSeam dataset and real-world datasets, as well as the ablation results for HP. As shown in Table~\ref{tab:ablation_siqs}, SeamPainter trained on SynSeam outperforms the model trained on datasets with single data augmentation only, while the use of prompts brings only a slight improvement to the model's performance. SeamPainter with hierarchical processing achieves significantly higher metrics than the original model, with the most obvious improvements in seam visibility and color consistency. The ablation results for HP are also presented in Fig.~\ref{fig:ablation}, where it can be observed that without the hierarchical processing strategy, the restoration results introduce a large number of hallucinations in the seam regions (highlighted by red boxes in the figure), whereas after incorporating this strategy, the restoration results introduce almost no hallucinations, directly validating the benefits of hierarchical processing.

\subsection{Limitation}
\begin{figure}[!htbp]

\centering
\includegraphics[width=\linewidth]{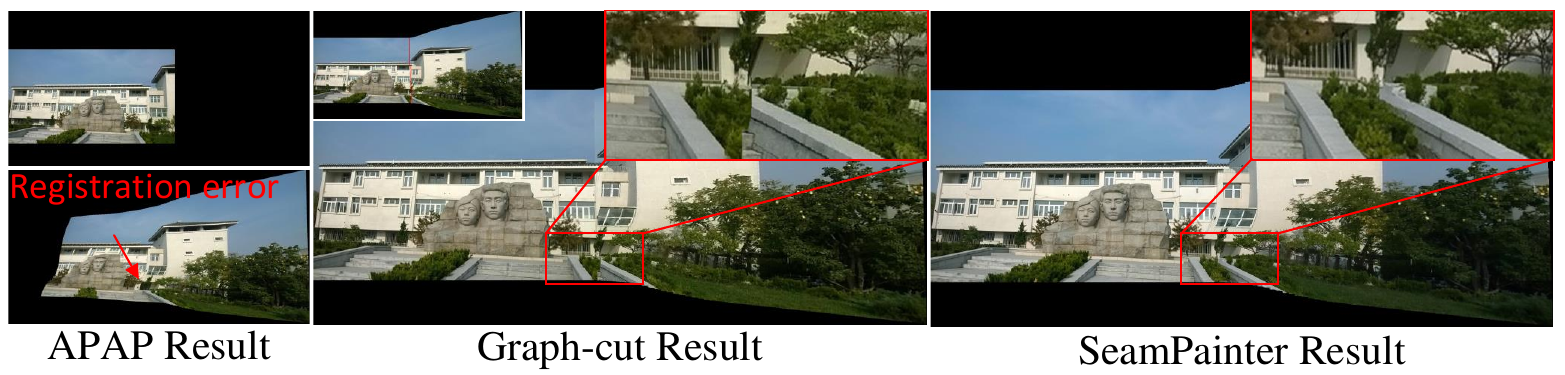}
\caption{A representative failure caused by a large upstream registration error. SeamPainter improves local continuity but cannot recover the severely misaligned structure.}
\label{fig:revision_failure}
\end{figure}

Despite SeamPainter's superior performance in seam restoration, the current approach still has certain limitations.When the upstream process produces (\textit{i.e.}, warping) severe misalignment, particularly in scenes with large parallax or dynamic objects, SeamPainter can improve visual continuity around the seam but cannot fully correct the geometric errors propagated from upstream processing, as shown in Fig.~\ref{fig:revision_failure}.

Because SeamPainter is built on a large-scale MLLM backbone, its inference is computationally expensive, requiring approximately 10--20 seconds and about 80~GB of GPU memory per image. Recent efficient generative models, including DreamLite~\cite{dreamlite} and SnapGen~\cite{snapgen}, have explored model-level acceleration strategies such as compact backbones and VAEs, few-step distillation, and low-bit quantization. These techniques provide concrete directions to improve SeamPainter efficiency in the future.

\begin{table}[t]
  \centering
  \caption{Ablation studies on different datasets. CJ and SD represent different data augmentations, while HP denotes hierarchical processing for seam defects.}
  \label{tab:ablation_siqs}
  \resizebox{1.0\linewidth}{!}{
  \begin{tabular}{cccccccccc}
    \toprule
    & & & & 
    \multicolumn{2}{c}{SynSeam} & 
    \multicolumn{3}{c}{Real-world Datasets} \\
    \cline{5-9}
    \multirow{2}{*}{CJ} & 
    \multirow{2}{*}{SD} & 
    \multirow{2}{*}{HP} & 
    \multirow{2}{*}{Prompt} & 
    \multirow{2}{*}{PSNR $\uparrow$} & 
    \multirow{2}{*}{SSIM $\uparrow$} & 
    Seam & 
    Color & 
    \multirow{2}{*}{Average $\uparrow$}  \\
    
   & & & & 
   & & 
   Visibility $\uparrow$    & 
   Consistency $\uparrow$  &  \\
    \midrule
    \checkmark &   & \checkmark  & \checkmark & 19.747 & 0.694 & 4.579 & 6.189 & 4.934 \\
      & \checkmark & \checkmark  & \checkmark & 20.352 & 0.708 & 4.893 & 6.027 & 5.176 \\
    \checkmark & \checkmark &    & \checkmark & 22.975 & 0.739 & 4.827 & 5.862 & 5.329 \\
    \checkmark & \checkmark & \checkmark &    & 23.531 & 0.755 & 5.148 & \textbf{6.260} & 5.718 \\
    \checkmark & \checkmark & \checkmark & \checkmark & \textbf{23.536} & \textbf{0.757} & \textbf{5.171} & 6.258 & \textbf{5.756} \\
    \bottomrule
  \end{tabular}
  }
\end{table}

\section{Conclusion}

This paper presents a novel stitch-and-repair paradigm for image stitching and introduces a generative model named \textit{SeamPainter} to remove seam defects. Unlike traditional methods that focus on alignment optimization and seam selection, the proposed approach directly performs high-fidelity generation and reconstruction on defect regions around the seam, thereby fundamentally eliminating structural misalignment and color fluctuation caused by seam-cutting. 
In addition, the model employs a fine-grained hierarchical processing strategy to adaptively handle varying degrees of defects, including a feature-level hierarchical augmentation mechanism and a constraint-level quality guidance. 
To support model training, we construct a synthetic dataset named SynSeam that simulates real seam defects and provides ground truth. Experimental results on both synthetic and real-world datasets show that \textit{SeamPainter} effectively removes seam defects and can be flexibly integrated into existing stitching pipelines, achieving superior performance to the current state-of-the-art methods.

    \bibliographystyle{IEEEtran}
	\bibliography{bib}


\begin{IEEEbiography}[{\includegraphics[width=1in,height=1.25in,clip,keepaspectratio]{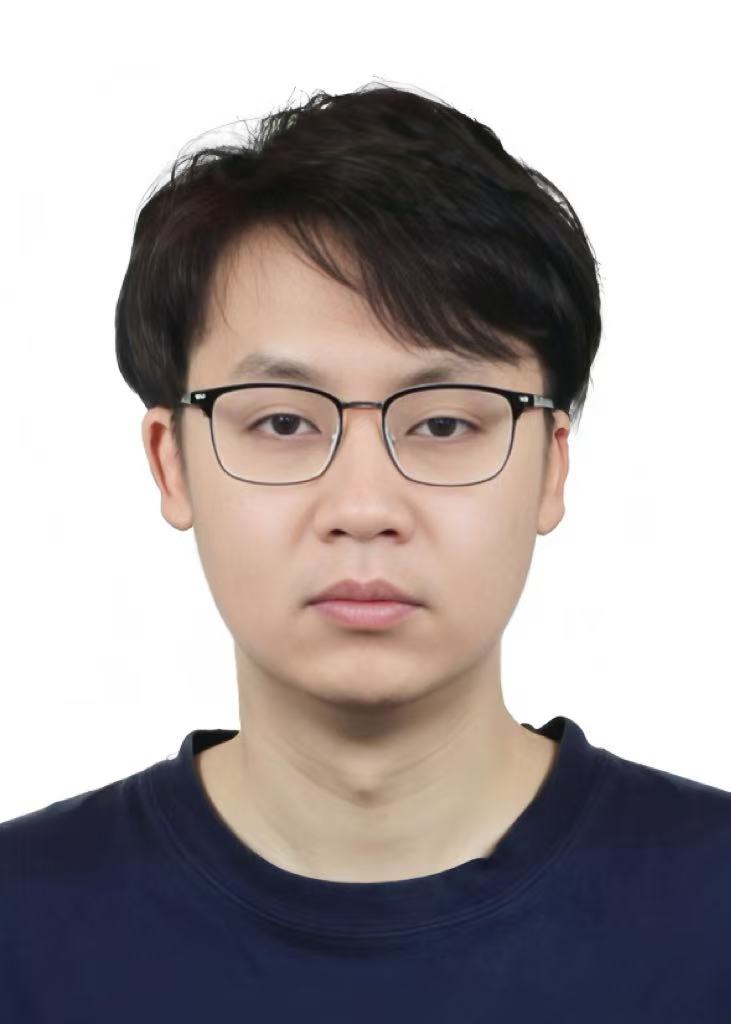}}]{Lang Nie}(Member, IEEE) is currently an Associate Professor at Chongqing University of Posts and Telecommunications, China. Prior to that, he received his B.S. and Ph.D. degrees from the School of Computer Science and Technology, Beijing Jiaotong University (BJTU) in 2019 and 2025. His current research interests include image and video processing, 3-D vision, and multi-view geometry.
\end{IEEEbiography}

\begin{IEEEbiography}[{\includegraphics[width=1in,height=1.25in,clip,keepaspectratio]{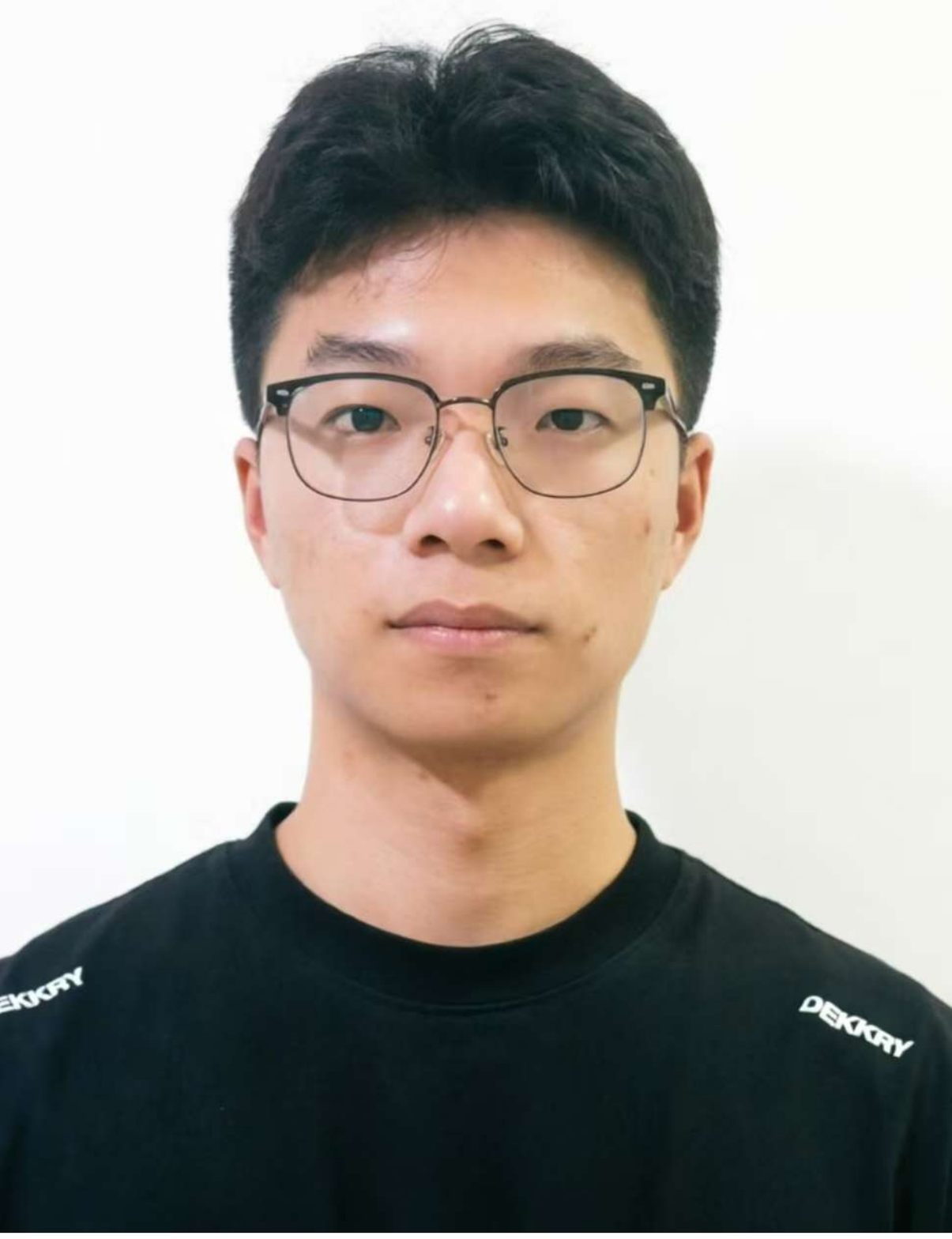}}]{Guanyu Chen} is currently a Master's student at Chongqing University of Posts and Telecommunications. His research interests include image processing and multi-view geometry.
\end{IEEEbiography} 

\begin{IEEEbiography}[{\includegraphics[width=1in,height=1.25in,clip,keepaspectratio]{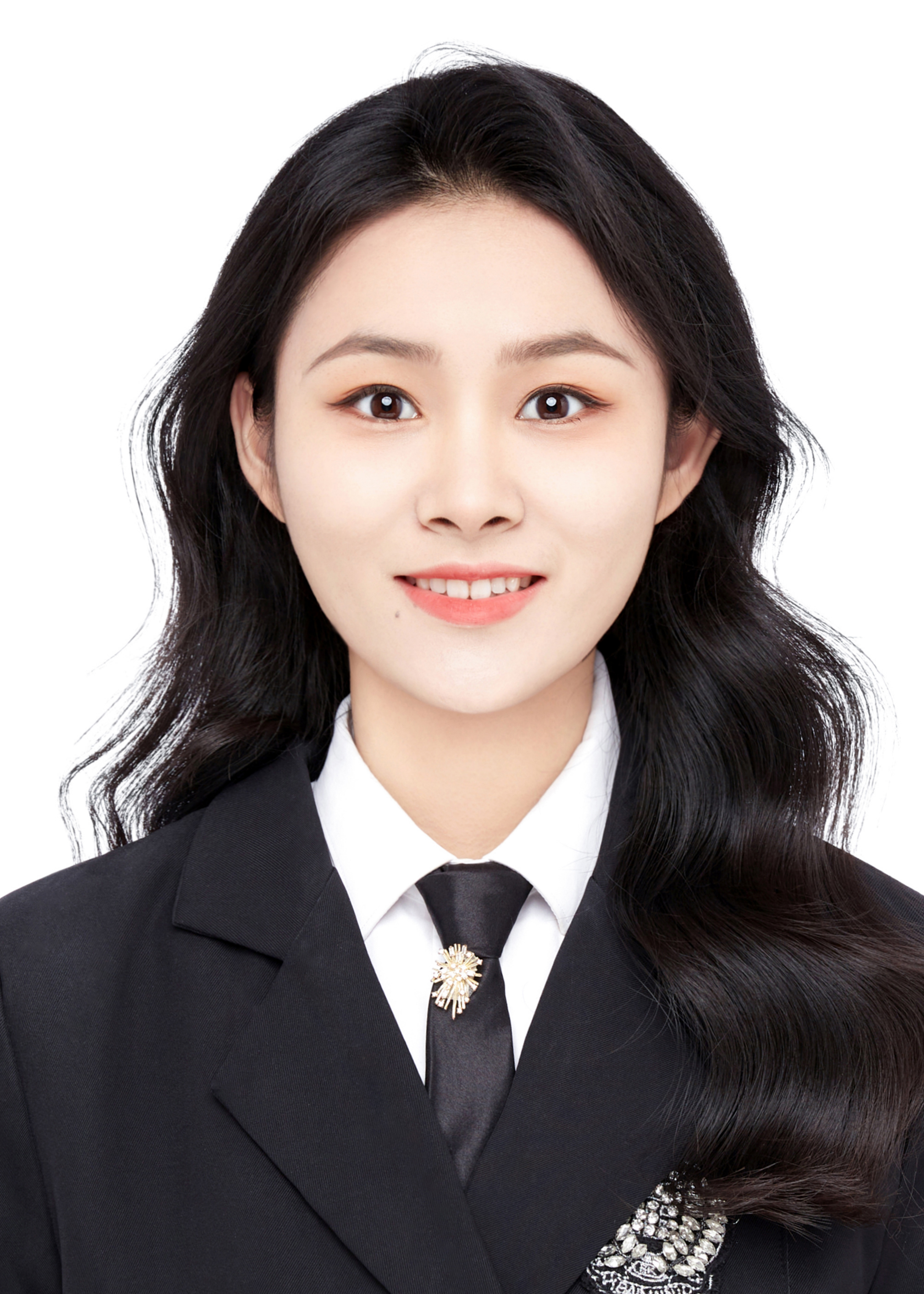}}]{Yuzhu Tao} is currently pursuing a master’s degree in artificial intelligence at the Institute of Information Science at Beijing Jiaotong University. Her current research interests focus on image processing.
\end{IEEEbiography} 

\begin{IEEEbiography}[{\includegraphics[width=1in,height=1.25in,clip,keepaspectratio]{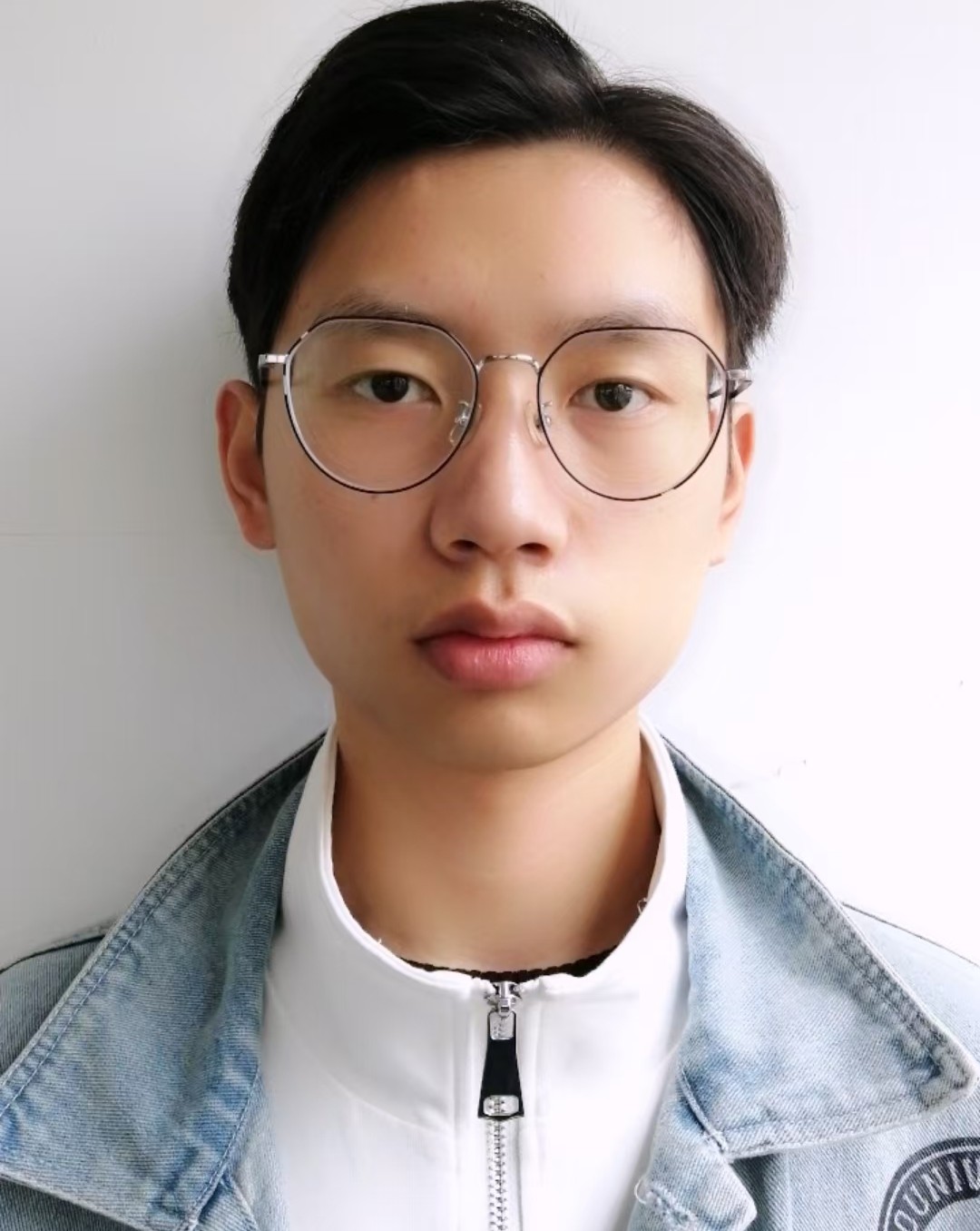}}]{Yuan Mei} is currently a PH.D. student at The Hong Kong Polytechnic University. His research interests include computer vision, multimodal information processing, and vision and language navigation.
\end{IEEEbiography}  
                             
\begin{IEEEbiography}[{\includegraphics[width=1in,height=1.25in,clip,keepaspectratio]{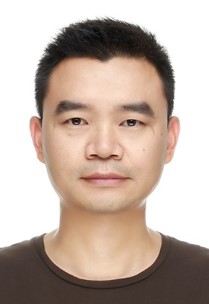}}]{Bin Xiao} (Senior Member, IEEE) is a Professor at Chongqing University of Posts and Telecommunications, Chongqing, China. He received the Ph.D. degree in computer science from Xidian University, Xi’an, China, in 2012. His research interests include image processing, pattern recognition, and digital watermarking.
\end{IEEEbiography}

\vfill

\end{document}